\documentclass[conference]{IEEEtran}
\IEEEoverridecommandlockouts

\usepackage{cite}
\usepackage{amsmath,amssymb,amsfonts}
\usepackage{algorithm}
\usepackage{algpseudocode}
\usepackage{booktabs}
\usepackage{multirow}
\usepackage{graphicx}
\usepackage{textcomp}
\usepackage{xcolor}
\def\BibTeX{{\rm B\kern-.05em{\sc i\kern-.025em b}\kern-.08em
    T\kern-.1667em\lower.7ex\hbox{E}\kern-.125emX}}
\begin{document}

\title{CoreEnt: Semantic Coreset Construction for Entity Summarization in Knowledge Graphs}

\author{\IEEEauthorblockN{Sohel Aman Khan}
\IEEEauthorblockA{\textit{Department of CSE} \\
\textit{IIIT-Delhi}\\
Delhi, India\\
sohelk@iiitd.ac.in}
\and
\IEEEauthorblockN{Raghava Mutharaju}
\IEEEauthorblockA{\textit{Mehta Family School of Data Science and AI} \\
\textit{IIT Palakkad}\\
Kerala, India\\
raghava@iitpkd.ac.in}
\and
\IEEEauthorblockN{Supratim Shit}
\IEEEauthorblockA{\textit{Department of CSE} \\
\textit{IIIT-Delhi}\\
Delhi, India\\
supratim@iiitd.ac.in}

}

\maketitle

\begin{abstract}
Knowledge graphs consist of many connected facts related to entities from the real world. It is hard to find the most appropriate facts about entities. Current approaches to the entity summarization task evaluate each possible fact independently, without taking into consideration semantic relationships between selected facts and generate fact-redundant summaries. We present CoreEnt, a novel entity summarization approach based on coreset construction techniques, which represents the summarization process as an optimization task of finding a subset of relevant facts. The method learns fact representations with respect to an entity that account for the saliency, informativeness, and complementarity of the facts. To unify the three different semantic views, we propose using Bhattacharyya Distance for fusing them into one unified space. CoreEnt employs a joint loss function based on contrastive learning and semantic fusion for training the model. Finally, CoreEnt uses a coreset construction approach for finding a compact fact summary according to the obtained semantic representations. Experimental results on benchmark datasets demonstrate that CoreEnt generates compact, informative, and semantically coherent entity summaries.
\end{abstract}


\section{Introduction}
Knowledge Graphs (KGs)~\cite{peng2023knowledge} have become a key framework for managing and analyzing interconnected semantic information. By encoding entities and their relationships in a graph, KGs enable efficient storage, retrieval, and reasoning over heterogeneous data. It enables applications such as question answering, recommendation systems, semantic search, and knowledge discovery~\cite{wang2024survey}. However, the increasing scale and connectivity of modern KGs introduce significant analytical challenges~\cite{wang2024survey}. Entities are often associated with numerous heterogeneous and semantically overlapping facts, making it difficult to identify their most representative characteristics. To address this challenge, entity summarization~\cite{LIU2021100647} aims to produce a compact and informative subset of entity-related facts that preserves the semantics characteristics of a target entity while supporting efficient exploration and reasoning over large-scale graph data.

Entity summarization has therefore emerged as an important task for generating concise and informative descriptions of entities from knowledge graphs~\cite{cheng2022generating, gunaratna2015faces, thalhammer2016linksum}. Existing studies formulate summarization as the selection of a subset of RDF triples or feature-property combinations under predefined size constraints~\cite{cheng2022generating, wei2019esa, liu2020deeplens, chen2022entity}. Early unsupervised methods rely on handcrafted criteria such as relatedness, informativeness, diversity, popularity, and redundancy reduction to rank candidate facts~\cite{sydow2013notion, gunaratna2015faces, thalhammer2016linksum, kroll2018bafrec}. Previous studies include RELIN~\cite{10.1007/978-3-642-25073-6_8}, DIVERSUM~\cite{sydow2013notion}, FACES-E~\cite{gunaratna2015faces}, LinkSUM~\cite{thalhammer2016linksum}, and BAFREC~\cite{kroll2018bafrec}, which emphasize relevance, diversity, or frequency–rarity trade-offs during fact selection. More recent supervised approaches, including ESA~\cite{wei2019esa}, DeepLENS~\cite{liu2020deeplens}, IRES~\cite{moradan2025untapping}, NEST~\cite{li2021neural}, and ESCS~\cite{chen2022entity}, learn semantic salience, indirect relationships, and contextual representations using textual and graph-based embeddings. Despite these differences, most of the methods still evaluate candidate facts largely independently based on salience or importance scores, while overlooking semantic interactions among selected facts.

Entity summaries are basically a set of facts about an entity that has semantic sense because the utility of a fact when included in an entity summary depends on what other facts are already in that entity summary. Independent ranking of the facts in an entity summary may produce an entity summary comprised of semantically relevant but redundant facts (i.e., similar or repeated information), producing a limited context of the facts that were included and not capturing all of the relevant complementary elements associated with the entity. For example, several highly ranked facts may be found in the entity summary that are similar to each other, while there are still several other facts that provide relevant but not necessarily contextually important information missing from the entity summary. Hence, we hypothesize that effective entity summarization requires a joint model of the fact-level salience and a set of fact-level semantic interactions as opposed to considering candidate triples independently.

To overcome this limitation, we have developed a novel learning framework capable of modelling the importance of each individual fact as well as the semantic relationship among groups of facts describing an entity. Inherent within this approach is the modality of learning representations of the entity conditioned on its semantics, to jointly model the semantic relevance, informative content, and inter-fact complementarity for a given entity. Building on recent developments in the areas of representation fusion and distributional alignment, a Bhattacharyya distance-based semantic fusion methodology has been developed and can be employed to align multiple differing semantic representations into one common embedding space. By explicitly modelling the semantic interactions among candidate facts, this framework produces concise, informative, coherent, and non-redundant entity summaries that provide a more accurate representation of the entity's semantic characteristics. Finally, the learned representations will be used to produce an entity semantic coreset for selecting the most representative subset of candidate facts for the summarisation of the entity of interest.

Our main contributions are as follows.

\begin{itemize}

\item We propose a novel entity summarization framework that formulates summarization as a semantic coreset construction problem, enabling the selection of a compact subset of facts that preserves the semantic characteristics of the original entity description.

\item We propose an entity-conditioned embedding framework that jointly models salience, informativeness, and complementarity to capture fact importance and inter-fact semantics, enabling semantic coreset construction of representative subsets that preserve the candidate set's semantic structure.

\item We propose a unified fusion system that will bring three different types of semantic knowledge together in one system for entity-based summaries. To our knowledge, this is the first application of Bhattacharyya Distance-based semantic alignment for multi-view representation fusion for knowledge graphs.

\item We conduct extensive experiments on benchmark datasets and demonstrate the effectiveness of the proposed framework compared with existing entity summarization methods.
\end{itemize}

\section{Related Work}
\subsection{Knowledge Graph Representation and Scalability}
Knowledge Graphs (KGs) are a fundamental infrastructure for AI applications such as semantic search, recommendation, and question answering~\cite{peng2023knowledge}. They represent knowledge through entities and relations encoded as RDF triples. However, large-scale KGs such as DBpedia, Freebase, and YAGO contain millions or billions of facts, making storage, querying, and exploration increasingly challenging. Consequently, compact knowledge representations that preserve essential semantic information while reducing complexity have become an important research direction~\cite{jalota2021lauren, wang2024survey}.

\subsection{Supervised Entity Summarization}
Supervised entity summarization methods learn to identify important triples from reference summaries. ESA~\cite{wei2019esa} employs attention-based sequence modeling but is sensitive to triple ordering. DeepLENS~\cite{liu2020deeplens} introduces permutation-invariant entity representations, although it relies primarily on textual semantics and does not explicitly exploit graph structure. DRESSED~\cite{liu2020entity} incorporates user feedback through reinforcement learning, while GATES~\cite{firmansyah2021gates} utilizes Graph Attention Networks to combine structural and semantic information. NEST~\cite{li2021neural} jointly models textual and structural knowledge using weak supervision, and ESCS~\cite{chen2022entity} formulates summarization as a set-completion problem that explicitly captures triple complementarity and salience.

\subsection{Unsupervised Entity Summarization}
Unsupervised methods avoid manual annotations and are therefore well-suited to evolving knowledge graphs. RELIN~\cite{10.1007/978-3-642-25073-6_8} ranks triples using relatedness and informativeness, while DIVERSUM~\cite{sydow2013notion} emphasizes diversity through relation-aware selection. MPSUM~\cite{wei2020mpsum} employs topic modeling, BAFREC~\cite{kroll2018bafrec} balances frequency and rarity, and FACES-E~\cite{gunaratna2015faces} uses hierarchical clustering to identify representative facts. Other approaches include CD~\cite{xu2016cd}, which formulates summarization as a diversity-aware optimization problem; LinkSUM~\cite{thalhammer2016linksum}, which leverages graph-based importance scores; KAFCA~\cite{Kim2018EntitySB}, which applies formal concept analysis; and INFO~\cite{cheng2022generating}, which employs set-cover optimization using external corpora. More recently, IRES~\cite{moradan2025untapping} exploits indirect relationships to improve summary informativeness and diversity.

\subsection{Coreset-Based Sampling for Data Summarization}
Coresets provide compact representations of large datasets while preserving approximation guarantees~\cite{feldman2011unified}. They have been extensively studied in clustering~\cite{feldman2013turning, bachem2018scalable, shit2022online}, regression~\cite{he2021secure, chhaya2020coresets, boutsidis2013near}, multilinear algebra~\cite{dasgupta2009sampling, chhaya2020streaming}, and non-decomposable objectives~\cite{malaviya2024simple}. Among existing approaches, sensitivity-based sampling estimates the contribution of each data point and samples accordingly, providing strong theoretical guarantees~\cite{feldman2017coresets, braverman2021efficient}. Recent studies have further explored semantic representation-based coreset selection, where representative subsets are chosen according to learned semantic similarity rather than predefined optimization objectives~\cite{9680708,Kim_2023_CVPR}. These developments motivate the representation-driven coreset framework proposed in CoreEnt.

Although existing entity summarization methods effectively model fact importance, most treat triples independently and therefore struggle to preserve the collective semantic characteristics of an entity. To address this limitation, CoreEnt formulates entity summarization as a semantic coreset construction problem, learning entity-conditioned representations and selecting compact subsets that preserve both fact-level importance and set-level semantic coherence.


\section{Preliminaries}
\textbf{Knowledge Graph (KG):} 
A Knowledge Graph (KG)~\cite{peng2023knowledge} is a graph-based structured representation of knowledge in which entities are represented as nodes and semantic relationships between entities are represented as labeled edges. Formally, a KG is defined as \( KG = (E, R, T) \), where \( E \) denotes the set of entities, \( R \) denotes the set of relations, and \( T \subseteq E \times R \times E \) represents the set of RDF triples encoding factual relationships among entities.\newline
\textbf{Candidate Set:}  
Given a knowledge graph $KG=(E, R, T)$, the candidate set of an entity $e_i \in E$ consists of all triples connected to entities that lie within the $t$-hop neighbourhood of $e_i$. In other words, the candidate set contains every triple whose subject or object entity belongs to the local $t$-hop neighbourhood surrounding the target entity $e_i$.\newline
\textbf{Entity Summarization:}
Given a knowledge graph $KG=(E, R, T)$ and a target entity $e \in E$, let $C(e)$ represent the corresponding candidate set of triples associated with $e$. The aim of entity summarization is to select a compact subset $S(e)\subseteq C(e)$, where $|S(e)|=k$ and $k \ll |C(e)|$, that captures the most important semantic characteristics of the target entity while reducing redundant information.\newline
\textbf{Coreset:} Let $C(e)$ denote the candidate set associated with a target entity $e$. A coreset is a compact subset $S(e)\subseteq C(e)$, where $|S(e)|=k$ and $k \ll |C(e)|$, that preserves the essential semantic characteristics of the original candidate set. The objective of entity summarization is to identify a representative subset whose induced semantic representation approximates that of $C(e)$, allowing the selected triples to capture the essential semantics of the complete entity description while reducing redundancy.


\section{Methodology}
\subsection{Problem Formulation}

Let $G = (E, R, T)$ denote a knowledge graph, where $E$, $R$, and $T$ represent the sets of entities, relations, and triples, respectively. For a target entity $e_t \in E$, we first construct its $t$-hop neighborhood and extract a set of candidate triples ${C}(e_t)=\{(s_i,r_i,o_i)\}_{i=1}^{N}$, where $s_i$, $r_i$, and $o_i$ denote the subject, predicate, and object of the $i$-th candidate fact. The goal of entity summarization is to generate a compact subset $S(e_t)\subseteq C(e_t)$ with $|S(e_t)|=k$ and $k\ll N$, such that the semantic representation induced by $S(e_t)$ closely approximates that of the complete candidate set $C(e_t)$. Consequently, the selected subset preserves the essential semantic characteristics of the target entity while providing a concise summary.

Unlike conventional ranking-based methods that independently score candidate triples, we formulate entity summarization as an entity-conditioned representative subset learning problem. In this setting, the semantic utility of a fact depends not only on its individual importance but also on its interaction with other selected facts, including redundancy, complementarity, and contextual coverage. To model these interactions, the proposed framework first learns entity-conditioned semantic representations that jointly capture salience, informativeness, and complementarity among candidate triples. Each candidate fact is transformed into a contextualized embedding conditioned on the target entity representation, enabling the framework to preserve both fact-level semantic importance and set-level contextual relationships. These learned semantic representations are subsequently aligned and optimized to construct compact, coherent, and representative entity summaries.
The proposed framework is designed as a supervised entity summarization approach. During training, positive samples are derived from gold summary annotations, allowing the model to learn entity-conditioned representations that capture semantic salience and contextual relevance. Although unsupervised entity summarization remains an important research direction, the current framework focuses on supervised learning and leaves weakly-supervised and unsupervised extensions as future work.

\begin{figure}[t] 
\centering 
\includegraphics[width=\columnwidth, height=0.45\textheight, keepaspectratio]{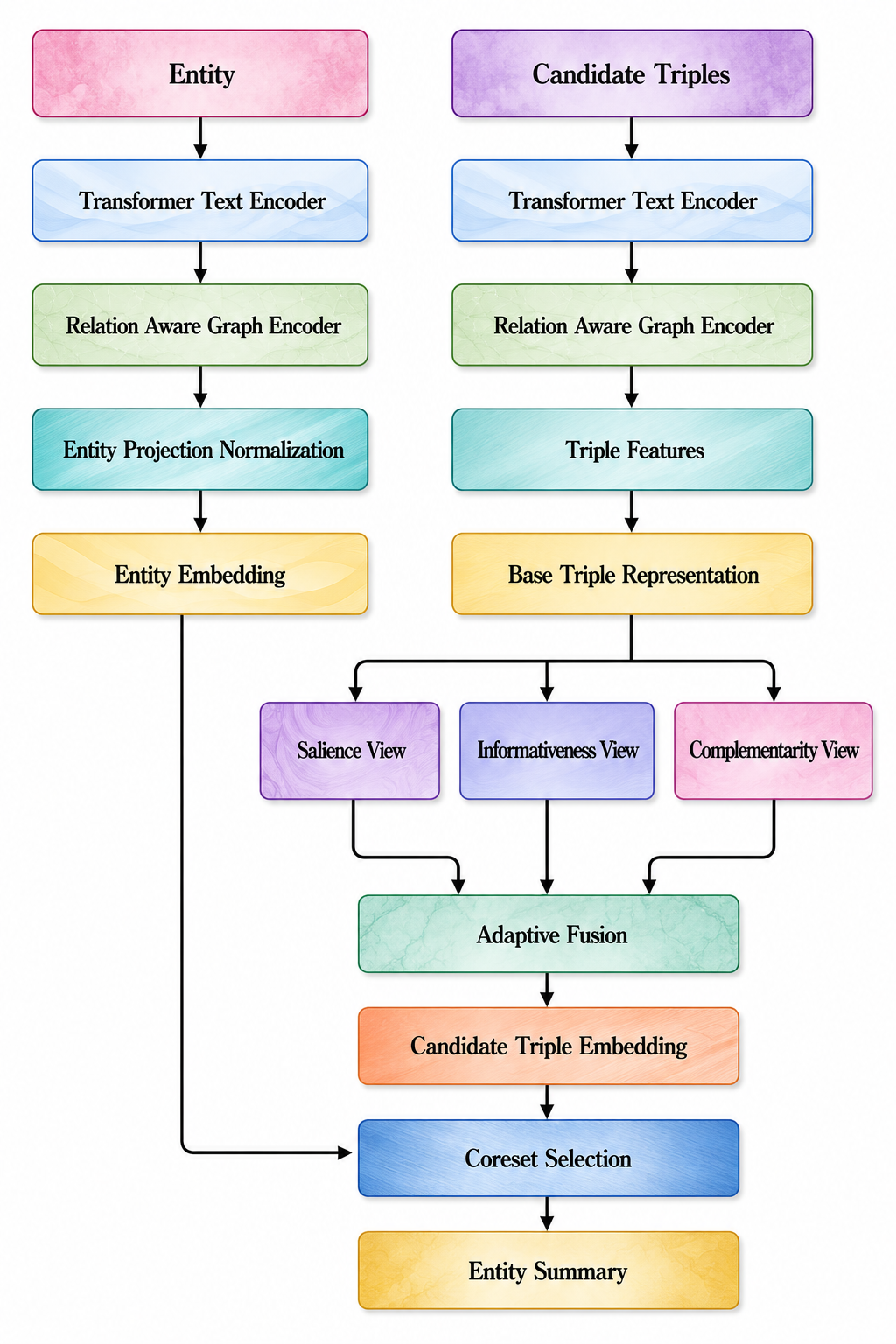} 
\caption{CoreEnt Framework} 
\label{fig:diagram} 
\end{figure}

\subsection{Framework Overview}

The proposed framework consists of four main components that jointly learn entity-conditioned semantic representations and construct representative entity summaries through coreset selection.

\begin{enumerate}
\item \textbf{Candidate Triple Extraction:} For a target entity $e_t$, a candidate set $C(e_t)$ is first constructed by extracting triples from its local $t$-hop neighborhood. This candidate set provides the semantic context from which the summary will be generated.

\item \textbf{Entity-Conditioned Representation Learning:} The framework learns contextualized representations for candidate triples by integrating textual semantics, graph structural information, statistical features, and target entity context. Three complementary semantic views, namely salience, informativeness, and complementarity, are learned to capture fact-level relevance and set-level semantic interactions.

\item \textbf{Semantic Fusion and Optimization:} The framework aligns salience, informativeness, and complementarity representations using a Bhattacharyya Distance-based semantic alignment objective, reducing distributional discrepancies among heterogeneous semantic views. The resulting unified embedding space is jointly optimized with a contrastive learning objective, encouraging representative facts to remain semantically close to the target entity while improving the coherence and consistency of the learned representations.

\item \textbf{Similarity-Driven Coreset Selection:} After training, entity-conditioned candidate embeddings are utilized to compute semantic similarity scores with respect to the target entity representation. Based on these scores, a top-$k$ coreset of representative triples is selected to generate a compact, coherent, and informative entity summary.

\end{enumerate}

Figure~\ref{fig:diagram} illustrates the overall workflow. By jointly modeling salience, informativeness, and complementarity, the framework preserves essential entity semantics while reducing redundancy and improving contextual coverage.

\subsection{Entity-Conditioned Representation Learning}

Given a target entity $e_t$ and its candidate triple set ${C}(e_t)=\{t_i=(s_i,r_i,o_i)\}_{i=1}^{N}$, the proposed framework learns entity-conditioned representations by jointly modeling salience, informativeness, and complementarity. This allows the model to capture both fact-level relevance and set-level semantic interactions among candidate triples.

First, textual representations are obtained for entity, predicate, and object tokens using a Transformer-based text encoder. For a token sequence $X$, the encoder computes $\mathbf{H}^{txt}=\mathrm{Transformer}(\mathrm{Emb}(X))$, and its sequence representation is obtained by masked mean pooling followed by projection as $\mathbf{x}^{txt}=\mathrm{Proj}(\mathrm{MeanPool}(\mathbf{H}^{txt}))$. Using this encoder, we obtain textual embeddings for graph nodes, predicates, and objects, denoted by $\mathbf{h}^{txt}_v$, $\mathbf{h}^{txt}_{r_i}$, and $\mathbf{h}^{txt}_{o_i}$, respectively.

To incorporate local structural information, we apply a relation-aware graph encoder over the $t$-hop neighbourhood of the target entity. For an edge $(u,r,v)$, the relation-aware message is computed as $\mathbf{m}_{u,r}=\mathbf{W}_m[\mathbf{h}_u;\mathbf{e}_r]$, where $\mathbf{h}_u$ is the source node representation and $\mathbf{e}_r$ is the relation embedding. The incoming messages are averaged at each destination node, and the node representation is updated as $\mathbf{h}^{g}_v=\mathrm{LN}(\mathbf{h}_v+\mathrm{Dropout}(\mathrm{GELU}(\mathbf{W}_s\mathbf{h}_v+\frac{1}{|\mathcal{N}(v)|}\sum_{u\in\mathcal{N}(v)}\mathbf{m}_{u,r})))$. Reverse edges are also added so that information can propagate bidirectionally in the local graph.

The target entity representation is constructed by combining its textual and graph-aware representations. Let $\mathbf{h}^{txt}_{e_t}$ and $\mathbf{h}^{g}_{e_t}$ denote the target entity textual and graph embeddings. We compute the base entity representation as $\mathbf{z}^{base}_e=\phi_e([\mathbf{h}^{txt}_{e_t};\mathbf{h}^{g}_{e_t};\mathbf{h}^{txt}_{e_t}\odot \mathbf{h}^{g}_{e_t};|\mathbf{h}^{txt}_{e_t}-\mathbf{h}^{g}_{e_t}|])$, where $\phi_e$ is a multilayer projection network. The final normalized entity embedding is then obtained as $\mathbf{z}_e=\mathrm{Norm}(\phi'_e(\mathbf{z}^{base}_e))$.

For each candidate triple $t_i=(s_i,r_i,o_i)$, we construct a base triple representation by integrating textual, structural, relational, entity-conditioned, and statistical features. Specifically, the input feature vector is defined as $\mathbf{x}_i=[\mathbf{h}^{txt}_{s_i};\mathbf{h}^{txt}_{r_i};\mathbf{h}^{txt}_{o_i};\mathbf{h}^{g}_{s_i};\mathbf{e}_{r_i};\mathbf{h}^{g}_{o_i};\mathbf{z}^{base}_e;\mathbf{h}^{txt}_{o_i}\odot\mathbf{z}^{base}_e;\mathbf{a}_i]$, where $\mathbf{a}_i$ denotes statistical features of the candidate triple. The base representation is computed as $\mathbf{h}^{base}_i=\phi_t(\mathbf{x}_i)$, where $\phi_t$ is a feed-forward projection network.

Based on $\mathbf{h}^{base}_i$, the framework learns three semantic views. The salience view measures the relevance of a candidate fact to the target entity and is computed as $\mathbf{h}^{sal}_i=\phi_{sal}([\mathbf{h}^{base}_i;\mathbf{z}^{base}_e;\mathbf{h}^{base}_i\odot\mathbf{z}^{base}_e;|\mathbf{h}^{base}_i-\mathbf{z}^{base}_e|])$. The informativeness view incorporates statistical evidence and is computed as $\mathbf{h}^{info}_i=\phi_{info}([\mathbf{h}^{base}_i;\mathbf{a}_i])$. The complementarity view captures set-level interactions among candidate triples using a Set Transformer over the candidate set, defined as $\mathbf{H}^{comp}=\phi_{comp}(\mathrm{SetTransformer}(\mathbf{H}^{base},\mathbf{M}))$, where $\mathbf{H}^{base}$ stacks all candidate representations and $\mathbf{M}$ is the candidate mask.

Finally, an adaptive fusion module integrates the three semantic views into a unified candidate representation. The view-specific fusion weights are computed as $\boldsymbol{\alpha}_i=\mathrm{softmax}(\phi_f([\mathbf{h}^{sal}_i;\mathbf{h}^{info}_i;\mathbf{h}^{comp}_i]))$, where $\boldsymbol{\alpha}_i=[\alpha^{sal}_i,\alpha^{info}_i,\alpha^{comp}_i]$. The fused representation is then obtained as $\mathbf{h}^{fused}_i=\alpha^{sal}_i\mathbf{h}^{sal}_i+\alpha^{info}_i\mathbf{h}^{info}_i+\alpha^{comp}_i\mathbf{h}^{comp}_i$. To preserve the original candidate semantics, the fused representation is combined with the base triple representation and projected as $\mathbf{z}_i=\mathrm{Norm}(\phi_o([\mathbf{h}^{base}_i;\mathbf{h}^{fused}_i]))$. The resulting entity-conditioned candidate embeddings $\mathbf{z}_i$ are used for similarity-driven coreset selection.

\subsection{Bhattacharyya Distance-Based Semantic Alignment}

The proposed framework learns three complementary semantic representations for each candidate triple, namely salience, informativeness, and complementarity. Since these semantic views capture different semantic characteristics of candidate facts, none of them alone is sufficient to fully represent the semantic structure of an entity summary. Therefore, effective entity summarization requires jointly integrating these complementary semantic views into a unified representation space. However, because these representations are learned from different objectives, their embeddings often exhibit heterogeneous distributional characteristics. Direct fusion methods such as concatenation, cosine similarity, or Euclidean alignment treat representations as point-wise vectors and therefore fail to explicitly model distributional mismatch among semantic spaces, which may reduce semantic coherence and representativeness.

To address this limitation, we employ a Bhattacharyya Distance (BD)-based semantic fusion mechanism to align the learned semantic representations before fusion. Unlike point-wise similarity measures, BD captures probabilistic overlap between normalized semantic activation distributions and therefore provides a smoother and distribution-aware alignment objective for heterogeneous semantic representations. Moreover, unlike asymmetric divergences such as the KL divergence, BD provides a symmetric semantic alignment objective that does not require selecting a reference semantic view during optimization. Compared with Rényi divergence, BD does not require an additional order parameter and directly measures the probabilistic overlap among semantic distributions. These properties make BD particularly suitable for aligning the salience, informativeness, and complementarity views in a cooperative multi-view learning setting.

Let $\mathbf{h}^{sal}_i$, $\mathbf{h}^{info}_i$, and $\mathbf{h}^{comp}_i$ denote the salience, informativeness, and complementarity representations of the $i$-th candidate triple, respectively. Each semantic representation is first transformed into a normalized semantic activation distribution using the softmax function as $\mathbf{p}^{sal}_i=\mathrm{softmax}(\mathbf{h}^{sal}_i)$, $\mathbf{p}^{info}_i=\mathrm{softmax}(\mathbf{h}^{info}_i)$, and $\mathbf{p}^{comp}_i=\mathrm{softmax}(\mathbf{h}^{comp}_i)$. Given two semantic distributions $\mathbf{p}_i$ and $\mathbf{q}_i$, the Bhattacharyya Distance is defined as $D_B(\mathbf{p}_i,\mathbf{q}_i)=-\log \left(\sum_j \sqrt{p_{ij}q_{ij}}\right)$, where $p_{ij}$ and $q_{ij}$ denote the normalized semantic activations corresponding to different semantic views of the same candidate triple.

Based on the pairwise semantic distributions, the overall Bhattacharyya alignment loss is computed as $\mathcal{L}_{BD}=\frac{1}{3}\left(D_B(\mathbf{p}^{sal},\mathbf{p}^{info})+D_B(\mathbf{p}^{sal},\mathbf{p}^{comp})+D_B(\mathbf{p}^{info},\mathbf{p}^{comp})\right)$. Minimizing this objective encourages the three semantic views to become distributionally aligned while preserving their complementary semantic characteristics. Consequently, the proposed fusion mechanism reduces semantic discrepancy among heterogeneous semantic views and improves the coherence and representativeness of the generated entity summaries.

\subsection{Training Objective}

The proposed framework is trained using a joint optimization objective that combines negative sampling-based contrastive learning and Bhattacharyya Distance-based semantic alignment. Given the learned target entity representation $\mathbf{z}_e$ and candidate triple representations $\mathbf{z}_i$, entity-triple similarity scores are computed using dot-product similarity as $s_i=\mathbf{z}_e^\top \mathbf{z}_i$.

For each target entity, the positive samples correspond to candidate triples that belong to the gold summary subset, while negative samples correspond to semantically less relevant triples sampled from the remaining candidate set. Let $\mathcal{P}$ and $\mathcal{N}$ denote the positive and negative candidate sets, respectively. Following the negative sampling objective used in Noise Contrastive Estimation (NCE), the contrastive loss is defined as $\mathcal{L}_{CL}=-\frac{1}{|\mathcal{P}|}\sum_{t_i\in\mathcal{P}}\left[\log \sigma(s_i-\gamma)+\frac{1}{k}\sum_{t_j\in\mathcal{N}}\log \sigma(\gamma-s_j)\right]$,

where $\sigma(\cdot)$ denotes the sigmoid function, $\gamma$ is the similarity margin, and $k$ is the number of negative samples. This objective encourages representative candidate triples to remain close to the target entity embedding while pushing semantically irrelevant facts farther apart in the learned representation space.

In addition, the Bhattacharyya Distance loss $\mathcal{L}_{BD}$ is jointly optimized to align the salience, informativeness, and complementarity representations before semantic fusion. Since these semantic views are learned from different objectives, direct fusion may introduce distributional mismatch and semantic inconsistency. Minimizing the BD loss reduces semantic discrepancy among heterogeneous semantic views while preserving their complementary characteristics.

The final training objective is formulated as $\mathcal{L}=\mathcal{L}_{CL}+\mathcal{L}_{BD}$. The model parameters are optimized using the Adam optimizer~\cite{kingma2014adam}. By jointly optimizing these objectives, the proposed framework learns semantically aligned and contextually representative embeddings for generating compact, coherent, and informative entity summaries.

\subsection{Semantic Coreset Construction}

After learning entity-conditioned semantic representations, the final summary is generated through semantic coreset construction. Let $C(e_t)$ denote the candidate triple set associated with target entity $e_t$, and let $\mathbf{z}_i$ denote the representation of candidate triple $t_i$. The semantic representation of the complete candidate set is computed as $\mu_C=\frac{1}{|C(e_t)|}\sum_{t_i\in C(e_t)} \mathbf{z}_i.$

Given a summary subset $S(e_t)$, its semantic representation is defined as $\mu_S=\frac{1}{|S(e_t)|}\sum_{t_i\in S(e_t)} \mathbf{z}_i.$ The objective is to construct a subset whose semantic representation approximates that of the complete candidate set. Formally, the semantic coreset is obtained by solving $S^*(e_t)=\arg\min_{S\subseteq C(e_t),,|S|=k}\left\|\mu_C-\mu_{S\cup\{t_i\}}\right\|_2^2$.
Since exhaustive search is computationally infeasible, we employ the semantic coreset construction procedure described in Algorithm~\ref{alg:semantic_coreset}. Starting from an empty subset, candidate triples are iteratively selected according to $q(t_i)=\mathbf{z}_e^\top\mathbf{z}_i-\left\|\mu_C-\mu_{S\cup\{t_i\}}\right\|_2^2$. where the first term measures relevance to the target entity and the second term encourages preservation of the semantic characteristics of the complete candidate set. At each iteration, the candidate with the highest score is added to the summary subset until $|S|=k$.

\begin{algorithm}[t]
\caption{Semantic Coreset Construction}
\label{alg:semantic_coreset}
\begin{algorithmic}[1]
\Require Candidate triple set $C(e_t)$; target entity embedding $\mathbf{z}_e$; candidate triple embeddings $\{\mathbf{z}_i\}_{t_i\in C(e_t)}$; summary size $k$
\Ensure Summary subset $S(e_t)$

\State $S \gets \emptyset$
\State $\displaystyle \mu_C \gets \frac{1}{|C(e_t)|}\sum_{t_i\in C(e_t)} \mathbf{z}_i$

\While{$|S| < k$}
    \State $t^* \gets \varnothing$
    \State $q^* \gets -\infty$

    \ForAll{$t_i \in C(e_t)\setminus S$}
        \State $\displaystyle \mu_{S\cup\{t_i\}} \gets
        \frac{1}{|S|+1}
        \left(
        \sum_{t_j\in S}\mathbf{z}_j+\mathbf{z}_i
        \right)$

        \State $\displaystyle q(t_i) \gets
        \mathbf{z}_e^\top \mathbf{z}_i
        -
        \left\|
        \mu_C-\mu_{S\cup\{t_i\}}
        \right\|_2^2$

        \If{$q(t_i) > q^*$}
            \State $q^* \gets q(t_i)$
            \State $t^* \gets t_i$
        \EndIf
    \EndFor

    \State $S \gets S\cup\{t^*\}$
\EndWhile

\State \Return $S(e_t)\gets S$
\end{algorithmic}
\end{algorithm}

\section{Evaluation}
We evaluate CoreEnt against representative supervised and unsupervised entity summarization methods on the DBpedia and LMDB datasets of ESBM v1.2~\cite{liu2020esbm}, and further assess its robustness on GA-ESBM, which enriches entity descriptions with additional 2-hop neighbourhood information.

\subsection{Datasets}
We evaluate CoreEnt on the ESBM benchmark v1.2~\cite{liu2020esbm} and its graph-augmented extension, GA-ESBM.

\textbf{ESBM}: ESBM contains manually annotated ground-truth entity summaries derived from DBpedia and LMDB. The DBpedia subset comprises 2,721 nodes, 4,309 edges, and 125 entities across five categories: \textit{Agent}, \textit{Event}, \textit{Location}, \textit{Species}, and \textit{Work}. The LMDB subset contains 1,853 nodes, 2,072 edges, and 50 entities from the \textit{Film} and \textit{Person} categories. Due to its high-quality reference summaries, ESBM is a widely adopted benchmark for entity summarization.

\textbf{GA-ESBM}: GA-ESBM extends ESBM with additional structural information from the original DBpedia and LMDB knowledge graphs. The augmented DBpedia subset contains 13,299 nodes and 72,390 edges, while the augmented LMDB subset contains 12,901 nodes and 24,952 edges. It restores omitted 1-hop relationships and incorporates entities and relations from the 2-hop neighbourhood of each target entity, providing richer contextual information for evaluating methods that leverage broader graph semantics.

\subsection{Evaluation Metrics}
We evaluate summary quality using \textit{F1-score} and \textit{Mean Average Precision (MAP)}.

\textbf{F1-score:} Let $S_m$ and $S_h$ denote the predicted and ground-truth summaries, respectively. The F1-score is computed as $F1=\frac{2PR}{P+R}$, where $P=\frac{|S_m \cap S_h|}{|S_m|}$ and $R=\frac{|S_m \cap S_h|}{|S_h|}$. Higher F1 values indicate greater agreement between the generated and reference summaries. Following the ESBM protocol, we report results for summary sizes $k \in {5,10}$. Overall performance is computed as a weighted average of the DBpedia and LMDB scores according to the number of evaluation entities in each dataset, i.e., $\textit{Score}=\frac{N_D}{N_D+N_L}\textit{Score}*{DBpedia}+\frac{N_L}{N_D+N_L}\textit{Score}*{LMDB}$, where $N_D$ and $N_L$ denote the numbers of entities in DBpedia and LMDB, respectively.

\textbf{MAP:} We further evaluate ranking quality using MAP, defined as $MAP=\frac{1}{n}\sum_{i=1}^{n}AP_i$, where $AP_i$ is the average precision for entity $i$. Unlike F1-score, MAP accounts for the ordering of retrieved triples and assesses ranking effectiveness. We report MAP@5 and MAP@10 and aggregate results using the same weighted averaging scheme as the F1-score. Higher MAP values indicate better ranking performance.

\subsection{Baseline Methods}

We compare CoreEnt against representative entity summarization methods spanning diverse methodological approaches, including both established and recent methods, to provide a comprehensive evaluation across different fact selection strategies.

\begin{itemize}

\item \textbf{RELIN}~\cite{10.1007/978-3-642-25073-6_8}: An unsupervised relevance-driven method that ranks candidate facts using a weighted random-walk model combining relatedness and informativeness.

\item \textbf{MPSUM}~\cite{wei2020mpsum}: A topic-modeling approach that leverages latent semantic structures and heuristic ranking strategies to select informative and representative summary facts.

\item \textbf{BAFREC}~\cite{kroll2018bafrec}: An unsupervised ranking framework that balances fact frequency and rarity to generate diverse and informative entity summaries.

\item \textbf{KAFCA}~\cite{Kim2018EntitySB}: A concept-based summarization method that employs Formal Concept Analysis to organize entity descriptions into hierarchical concept structures and select representative facts.

\item \textbf{IRES}~\cite{moradan2025untapping}: A recent graph-based entity summarization framework that exploits indirect relationships through relational graph neural networks and anti-community detection to generate diverse and informative summaries.

\end{itemize}

To ensure a fair comparison, all methods are evaluated on the latest ESBM v1.2 benchmark~\cite{liu2020esbm} and its graph-augmented counterpart, GA-ESBM, using the same evaluation protocol and summary sizes. 

\subsection{Baseline Comparison}

\begin{table}[t]
\scriptsize

\centering
\caption{Performance comparison on ESBM and GA-ESBM.}
\label{tab:results}

\begin{tabular}{l|cc|cc|cc}
\hline
\multirow{2}{*}{Method} &
\multicolumn{6}{c}{F1-score on ESBM} \\
\cline{2-7}
& \multicolumn{2}{c|}{DBpedia}
& \multicolumn{2}{c|}{LMDB}
& \multicolumn{2}{c}{All} \\
& Top-5 & Top-10 & Top-5 & Top-10 & Top-5 & Top-10 \\
\hline
RELIN  & 0.248 & 0.444 & 0.270 & 0.332 & 0.254 & 0.412 \\

MPSUM  & 0.291 & 0.489 & 0.248 & 0.410 & 0.280 & 0.463 \\

BAFREC & 0.307 & 0.445 & 0.318 & 0.294 & 0.311 & 0.400 \\

KAFCA  & 0.300 & 0.492 & 0.213 & 0.387 & 0.261 & 0.439 \\

IRES & 0.311 & 0.522 & 0.334 & 0.431 & 0.320 & 0.497 \\

CoreEnt & \textbf{0.326} & \textbf{0.540} & \textbf{0.349} & \textbf{ 0.448} & \textbf{0.337} & \textbf{0.515} \\
\hline

\multicolumn{7}{c}{\textbf{MAP on ESBM}}\\
\hline
RELIN  & 0.126 & 0.275 & 0.137 & 0.204 & 0.129 & 0.255 \\

MPSUM  & 0.164 & 0.312 & 0.136 & 0.240 & 0.156 & 0.292 \\

BAFREC & 0.173 & 0.259 & 0.142 & 0.114 & 0.159 & 0.217 \\

KAFCA  & 0.184 & 0.319 & 0.122 & 0.225 & 0.167 & 0.293 \\

IRES & 0.192 & 0.349 & 0.211 & 0.258 & 0.198 & 0.324 \\

CoreEnt & \textbf{0.210} & \textbf{0.365} & \textbf{0.227} & \textbf{0.275} & \textbf{0.216} & \textbf{0.342} \\
\hline

\multicolumn{7}{c}{\textbf{F1-score on GA-ESBM}}\\
\hline
RELIN  & 0.194 & 0.423 & 0.186 & 0.298 & 0.193 & 0.390 \\

MPSUM  & 0.220 & 0.433 & 0.161 & 0.339 & 0.203 & 0.407 \\

BAFREC & 0.130 & 0.165 & 0.139 & 0.114 & 0.133 & 0.151 \\

KAFCA  & 0.166 & 0.355 & 0.093 & 0.234 & 0.146 & 0.319 \\

IRES  & 0.318 & 0.517 & 0.286 & 0.419 & 0.309 & 0.489 \\

CoreEnt & \textbf{0.337} & \textbf{0.535} & \textbf{0.304} & \textbf{0.435} & \textbf{0.326} & \textbf{0.507} \\

\hline

\multicolumn{7}{c}{\textbf{MAP on GA-ESBM}}\\
\hline
RELIN  & 0.111 & 0.258 & 0.097 & 0.174 & 0.108 & 0.236 \\

MPSUM  & 0.119 & 0.272 & 0.075 & 0.164 & 0.112 & 0.240 \\

BAFREC & 0.060 & 0.077 & 0.068 & 0.025 & 0.062 & 0.061 \\

KAFCA  & 0.089 & 0.192 & 0.038 & 0.103 & 0.072 & 0.033 \\

IRES  & 0.198 & 0.350 & 0.153 & 0.235 & 0.186 & 0.316 \\

CoreEnt & \textbf{0.216} & \textbf{0.368} & \textbf{0.170} & \textbf{0.251} & \textbf{0.202} & \textbf{0.334} \\
\hline
\end{tabular}
\end{table}

Table~\ref{tab:results} reports the performance of CoreEnt and competing methods on ESBM and GA-ESBM using F1-score and MAP. Overall, CoreEnt consistently achieves the best results across all evaluation settings, demonstrating the effectiveness of jointly modeling salience, informativeness, and complementarity within a coreset-based summarization framework.

On ESBM, CoreEnt achieves the highest overall F1-scores of 0.337 and 0.515 for Top-5 and Top-10 summaries, outperforming the strongest baseline, IRES, which obtains 0.320 and 0.497, respectively. Similarly, CoreEnt achieves the best MAP@5 and MAP@10 scores of 0.216 and 0.342, compared with 0.198 and 0.324 for IRES. These results indicate improved summary selection and ranking quality through the learned entity-conditioned representations.

The advantage is more pronounced on GA-ESBM, where CoreEnt achieves overall F1-scores of 0.326 and 0.507, exceeding IRES by 5.5\% and 3.7\%, respectively. CoreEnt also obtains the highest MAP@5 and MAP@10 scores of 0.202 and 0.334, compared with 0.186 and 0.316 for IRES. These improvements suggest that the proposed framework effectively exploits the richer semantic context provided by additional graph structure and multi-hop relationships.

Traditional unsupervised methods, including RELIN, MPSUM, BAFREC, and KAFCA, generally perform worse, particularly on GA-ESBM, where the enlarged candidate space increases summarization difficulty. Overall, the results demonstrate that modeling entity summarization as a representative subset selection problem enables CoreEnt to generate more informative, coherent, and representative summaries than existing baselines.



\subsection{Statistical Significance} 
We compare CoreEnt with IRES using a paired statistical significance test, obtaining a p-value of 0.038, confirming statistically significant improvements. McNemar's test has similarly been used for this purpose~\cite{batra2025melody}. This result provides further evidence of CoreEnt's effectiveness and robustness.


\subsection{Ablation Study}

\begin{table}[t]
\scriptsize
\setlength{\tabcolsep}{4pt}
\centering
\caption{Ablation study of CoreEnt}
\label{tab:ablation}

\begin{tabular}{l|cc|cc|cc}
\hline
\multirow{2}{*}{Method} &
\multicolumn{6}{c}{F1-score on ESBM} \\
\cline{2-7}
& \multicolumn{2}{c|}{DBpedia}
& \multicolumn{2}{c|}{LMDB}
& \multicolumn{2}{c}{All} \\
& Top-5 & Top-10 & Top-5 & Top-10 & Top-5 & Top-10 \\
\hline
CoreEnt w/o Sal      & 0.163 & 0.270 & 0.175 & 0.224 & 0.169 & 0.258 \\

CoreEnt w/o Info     & 0.179 & 0.297 & 0.192 & 0.246 & 0.185 & 0.283 \\

CoreEnt w/o Comp     & 0.130 & 0.216 & 0.140 & 0.179 & 0.135 & 0.206 \\

CoreEnt w/o BD        & 0.214 & 0.389 & 0.222 & 0.357 & 0.218 & 0.380 \\

CoreEnt w/o Info,Comp   & 0.081 & 0.135 & 0.087 & 0.112 & 0.084 & 0.129 \\

CoreEnt w/o Sal,Comp  & 0.049 & 0.081 & 0.052 & 0.067 & 0.051 & 0.077 \\

CoreEnt w/o Sal,Info  & 0.098 & 0.162 & 0.105 & 0.134 & 0.101 & 0.155 \\
\hline

\multicolumn{7}{c}{\textbf{MAP on ESBM}}\\
\hline
CoreEnt w/o Sal      & 0.105 & 0.183 & 0.114 & 0.138 & 0.108 & 0.171 \\

CoreEnt w/o Info     & 0.116 & 0.201 & 0.125 & 0.151 & 0.119 & 0.188 \\

CoreEnt w/o Comp     & 0.084 & 0.146 & 0.091 & 0.110 & 0.086 & 0.137 \\

CoreEnt w/o BD        & 0.174 & 0.228 & 0.119 & 0.236 & 0.176 & 0.220 \\

CoreEnt w/o Info,Comp   & 0.053 & 0.091 & 0.057 & 0.069 & 0.054 & 0.086 \\

CoreEnt w/o Sal,Comp  & 0.032 & 0.055 & 0.034 & 0.041 & 0.032 & 0.051 \\

CoreEnt w/o Sal,Info  & 0.063 & 0.110 & 0.068 & 0.083 & 0.065 & 0.103 \\
\hline
\multicolumn{7}{c}{\textbf{F1-score on GA-ESBM}}\\
\hline
CoreEnt w/o Sal      & 0.169 & 0.268 & 0.152 & 0.218 & 0.163 & 0.254 \\

CoreEnt w/o Info     & 0.185 & 0.294 & 0.167 & 0.239 & 0.179 & 0.279 \\

CoreEnt w/o Comp     & 0.135 & 0.214 & 0.122 & 0.174 & 0.130 & 0.203 \\

CoreEnt w/o BD        & 0.218 & 0.387 & 0.206 & 0.352 & 0.214 & 0.377 \\

CoreEnt w/o Info,Comp   & 0.084 & 0.134 & 0.076 & 0.109 & 0.082 & 0.127 \\

CoreEnt w/o Sal,Comp  & 0.051 & 0.080 & 0.046 & 0.065 & 0.049 & 0.076 \\

CoreEnt w/o Sal,Info  & 0.101 & 0.161 & 0.091 & 0.131 & 0.098 & 0.152 \\
\hline
\multicolumn{7}{c}{\textbf{MAP on GA-ESBM}}\\
\hline
CoreEnt w/o Sal          & 0.119 & 0.202 & 0.094 & 0.138 & 0.111 & 0.184 \\

CoreEnt w/o Info   & 0.125 & 0.212 & 0.098 & 0.145 & 0.117 & 0.191 \\

CoreEnt w/o Comp   & 0.097 & 0.155 & 0.077 & 0.105 & 0.091 & 0.140 \\

CoreEnt w/o BD           & 0.181 & 0.229 & 0.120 & 0.190 & 0.176 & 0.217 \\

CoreEnt w/o Info,Comp        & 0.054 & 0.092 & 0.043 & 0.063 & 0.050 & 0.084 \\

CoreEnt w/o Sal,Comp  & 0.029 & 0.033 & 0.029 & 0.026 & 0.025 & 0.055 \\

CoreEnt w/o Sal,Info  & 0.042 & 0.085 & 0.036 & 0.058 & 0.050 & 0.070 \\
\hline
\end{tabular}

\end{table}

Table~\ref{tab:ablation} evaluates the contribution of the salience, informativeness, complementarity, and Bhattacharyya Distance alignment modules.

The complete CoreEnt model consistently achieves the best performance on both ESBM and GA-ESBM, confirming the effectiveness of integrating all semantic views. Removing any component leads to noticeable performance degradation, indicating that each contributes complementary information for summary generation.

Among the individual components, removing the complementarity or BD modules with conventional feature concatenation causes drops in F1-score and MAP, highlighting the importance of modeling inter-fact relationships and aligning heterogeneous semantic representations. The salience and informativeness views also contribute substantially, as their removal consistently reduces performance across all datasets.

Performance declines further when multiple semantic views are removed simultaneously, particularly for the w/o Sal, Comp and w/o Info, Comp variants. These results demonstrate that salience, informativeness, and complementarity capture distinct yet complementary aspects of entity semantics. Overall, the ablation study validates the design of CoreEnt and shows that the joint integration of all components is essential for achieving optimal summarization performance.

\subsection{Limitations}
Despite its effectiveness, CoreEnt has some limitations. CoreEnt depended on ground truth entity summaries, which may not be available for many knowledge graphs. Furthermore, although the proposed semantic coreset objective preserves semantic properties in the learned embedding space, it does not provide the theoretical approximation guarantees of classical coreset methods.



\section{Conclusion}
We presented CoreEnt, a coreset-based framework for entity summarization that jointly models salience, informativeness, and complementarity. Bhattacharyya Distance-based fusion and semantic coreset selection produce compact and coherent summaries. Experimental results on ESBM and GA-ESBM demonstrate consistent improvements over existing methods.


\section{Ethics and Generative AI Statement}
This study uses publicly available datasets for research purposes only. Generative AI tools were used solely for language refinement and did not contribute to the methodology, experiments, or interpretation of results.

\section*{Acknowledgments}
The authors gratefully acknowledge the partial support provided by the Infosys Centre for Artificial Intelligence (CAI), IIIT-Delhi. Supratim acknowledges the support received from the Anusandhan National Research Foundation (ANRF/ECRG/2024/000959/ENS). The work was partially funded through the generous support of these organizations.

\bibliographystyle{IEEEtran}
\bibliography{ref}







\end{document}